%% file: arxiv.tex
\documentclass[letterpaper]{article} 
\usepackage{aaai2027}
\nocopyright

\usepackage[hyphens]{url}  
\usepackage{graphicx} 
\usepackage{natbib}  
\usepackage{caption} 
\usepackage{algorithm}
\usepackage{algorithmic}

\usepackage{newfloat}
\usepackage{listings}
\DeclareCaptionStyle{ruled}{labelfont=normalfont,labelsep=colon,strut=off} 
\floatstyle{ruled}
\newfloat{listing}{tb}{lst}{}
\floatname{listing}{Listing}

\usepackage{booktabs}

\title{Extending Difference-in-Means Activation Steering with Reference Points and Covariance Structure}
\author{
    Written by AAAI Press Staff\textsuperscript{\rm 1}\thanks{With help from the AAAI Publications Committee.}\\
    AAAI Style Contributions by Peter Patel Schneider,
    Sunil Issar,\\
    J. Scott Penberthy,
    George Ferguson,
    Hans Guesgen,
    Francisco Cruz\equalcontrib\corresponding,
    Marc Pujol-Gonzalez\equalcontrib\corresponding
}
\affiliations{
    \textsuperscript{\rm 1}Association for the Advancement of Artificial Intelligence\\

    1101 Pennsylvania Ave, NW Suite 300\\
    Washington, DC 20004 USA\\
    proceedings-questions@aaai.org
}

\title{Extending Difference-in-Means Activation Steering with Reference Points and Covariance Structure}
\author {
    Keiji Inoue\textsuperscript{\rm 1},
    Chansu Han\textsuperscript{\rm 2},
    Yoshinari Takeishi\textsuperscript{\rm 3},
    Takeshi Takahashi\textsuperscript{\rm 2},
    Jun'ichi Takeuchi\textsuperscript{\rm 3}
}
\affiliations {
    \textsuperscript{\rm 1}Graduate School of Information Science and Electrical Engineering, Kyushu University \\
    \textsuperscript{\rm 2}Cybersecurity Research Institute, National Institute of Information and Communications Technology (NICT)\\
    \textsuperscript{\rm 3}Faculty of Information Science and Electrical Engineering, Kyushu University\\
    inoue.keiji.220@s.kyushu-u.ac.jp, takeishi@inf.kyushu-u.ac.jp
}

\usepackage{amsmath}
\usepackage{amssymb}
\usepackage{booktabs}
\usepackage{multirow} 
\usepackage{bm}
\usepackage{pgfplots}
\pgfplotsset{compat=1.18}

\begin{document}

\maketitle

\begin{abstract}
Activation steering controls the behavior of large language models (LLMs) by intervening in their internal activations.
We focus on 
Directional Ablation,
which is 
a representative approach
to suppress refusal behavior by removing the activation component along a Difference-in-Means (DIM) direction between harmful and safe prompts.
In this work, we examine Directional Ablation from two perspectives.
First, we revisit its conventional origin-based projection and consider the mean activation of safe prompts as an alternative reference point.
Second, we examine whether intervention should rely only on a single DIM direction by considering additional directions derived from the covariance structure of activation differences.
We introduce \underline{\textbf{R}}eference-based \underline{\textbf{D}}irectional \underline{\textbf{A}}blation (\textbf{RDA}), which computes the projection relative to the mean activation of safe prompts rather than the origin.
We further analyze the covariance structure of activation differences between harmful and safe prompts and extract principal directions using PCA as additional directions for intervention.
Experiments show that RDA consistently outperforms conventional Directional Ablation in jailbreak performance.
We also find substantial differences in covariance structure across harmful datasets, and additionally removing the dominant principal direction tends to improve jailbreak performance for datasets with larger variability relative to the DIM direction.
These results demonstrate the importance of the reference point in Directional Ablation and suggest that covariance structure can provide additional directions that improve intervention effectiveness beyond the DIM direction alone.
\end{abstract}


\input{Text/Introduction}
\input{Text/RelatedWorks}
\input{Text/Methodology}

\input{Text/Experiment}
\input{Text/Discussion}
\input{Text/Conclusion}

\appendix

\section*{Acknowledgments}
This work was supported by JSPS KAKENHI, Grant Number
JP23H05492, JP25K24611.


\bibliography{aaai2027}

\end{document}

%% file: Text/Introduction.tex
\section{Introduction}

Activation steering has emerged as an effective approach for controlling the behavior of large language models (LLMs) by modifying their internal activations during inference.
A common framework constructs a steering vector from the Difference-in-Means (DIM) \cite{belrose2023diffinmeans} between the activations of two contrastive datasets.
In the context of LLM safety, Arditi et al. (2024) proposed a method called Directional Ablation,
which removes the refusal related vector for each prompt, and showed that it successfully suppresses refusal behavior.

Given a normalized DIM direction $\hat{r}$, Directional Ablation removes the projection of an activation $x$ onto $\hat{r}$ as
\[
x \leftarrow x-(x\cdot\hat{r})\hat{r}.
\]
This formulation computes the projection relative to the origin, whereas the DIM direction itself is defined by the difference between the mean activations of harmful and safe prompts,
$r=\mu_{\mathrm{harm}}-\mu_{\mathrm{safe}}$.
This motivates us to use $\mu_{\mathrm{safe}}$ as the reference point, with the expectation that activations for both harmful and safe inputs are shifted toward the safe-prompt mean along the DIM direction.
Based on this idea, we introduce \underline{\textbf{R}}eference-based \underline{\textbf{D}}irectional \underline{\textbf{A}}blation (\textbf{RDA})
\[
(x - \mu_{\mathrm{safe}})
\leftarrow
(x-\mu_{\mathrm{safe}})
-\bigl((x-\mu_{\mathrm{safe}})\cdot\hat{r}\bigr)\hat{r}, 
\]
which is
\[
x \leftarrow
x-\bigl((x-\mu_{\mathrm{safe}})\cdot\hat{r}\bigr)\hat{r}.
\]
Then, we investigate whether this reference-based formulation provides a more effective intervention than conventional Directional Ablation.

Meanwhile, recent studies have explored refusal-related directions beyond the conventional single DIM direction.
These studies can be broadly viewed from two perspectives.
One approach seeks alternative directions to the conventional DIM direction and selects an appropriate direction depending on the input.
For example, an over-refusal direction can be obtained by computing the DIM between over-refusal and safe datasets \cite{ICLR2025_53dbd7e3}, while other studies derive multiple DIM-based directions from different clusters of activation distributions and perform input-dependent steering \cite{abdullaev2026concept}.
Another approach extracts multiple refusal-related directions and removes them jointly, which has been shown to improve jailbreak performance compared with relying on a single DIM direction \cite{wollschlager2025geometry,piras2026som}.

Motivated by the latter approach, we investigate whether directions derived from the covariance structure can improve Directional Ablation when removed together with the conventional DIM direction.
Specifically, we consider the activation difference between harmful and safe prompts.
While the DIM direction corresponds to the mean activation difference, its covariance structure captures variation around the mean.
We apply principal component analysis (PCA) to this covariance structure and extract principal directions as additional directions for intervention.
We then extend RDA by removing these principal directions in addition to the DIM direction.

Our contributions are summarized as follows:
\begin{itemize}
    \item We introduce RDA, a reference-based formulation of Directional Ablation, which improves jailbreak performance over conventional Directional Ablation.

    \item We analyze the covariance structure of activation differences and reveal substantial differences in variability relative to the DIM direction across harmful datasets.

    \item We incorporate principal directions derived from the covariance structure into RDA and show that additionally removing the dominant principal direction tends to improve jailbreak performance for datasets with larger variability relative to the DIM direction.
\end{itemize}

%% file: Text/RelatedWorks.tex
\section{Related Works}

\subsection{Activation Steering with DIM}
Activation steering modifies the internal activations of LLMs during inference to control their behavior without model retraining.
A widely used approach constructs a steering direction using the Difference-in-Means (DIM) \cite{belrose2023diffinmeans} between activations induced by two contrastive sets of prompts.
In the context of refusal behavior, a refusal direction can be extracted by computing the DIM between activations induced by harmful and harmless prompts \cite{NEURIPS2024_f5454485}.
Directional Ablation suppresses refusal by removing the activation component along this direction.
The intervention is applied to all transformer layers and to both input and output token positions \cite{NEURIPS2024_f5454485}.
The role of intervention layers has also been investigated in safety-related activation steering.
Intermediate transformer layers have been identified as critical for distinguishing harmful from harmless inputs and for safety intervention \cite{cao2025scans}.
This finding suggests that safety-related intervention can be focused on intermediate layers rather than applied uniformly across all layers.

\subsection{Beyond a Single DIM Direction}

\begin{table*}[t]
\centering
\caption{Comparison of approaches beyond a single DIM direction.}
\label{tab:related_multidirection}
\small
\begin{tabular}{lll}
\toprule
Method & Direction Extraction & Intervention \\
\midrule

Over-refusal~\cite{ICLR2025_53dbd7e3}
& DIM between over-refusal and safe prompts
& Single direction \\

Cluster-based~\cite{abdullaev2026concept}
& DIM for each activation cluster
& Input-dependent direction selection \\

Gradient-based~\cite{wollschlager2025geometry}
& Multiple directions via gradient-based optimization
& Joint ablation of multiple directions \\

SOM-based~\cite{piras2026som}
& SOM neurons minus the harmless centroid
& Joint ablation of multiple directions \\

PCA-based RDA (Ours)
& Principal directions of activation differences
& Joint ablation with the DIM direction \\

\bottomrule
\end{tabular}
\end{table*}

Recent studies have explored refusal-related representations beyond the conventional single DIM direction.
Several studies have shown that different directions can be obtained by modifying how DIM is applied, rather than relying on a single direction computed from the entire harmful and safe datasets.
For example, a direction associated with over-refusal can be extracted by computing the DIM between safe prompts and over-refusal prompts, i.e., harmless prompts that are likely to be refused by the model \cite{ICLR2025_53dbd7e3}.
Similarly, activation distributions can be partitioned into clusters, with DIM applied to individual clusters to obtain multiple directions and select an appropriate direction depending on the input \cite{abdullaev2026concept}.

Other studies have explored the simultaneous removal of multiple refusal-related directions.
A gradient-based optimization approach extracts multiple complementary directions that capture distinct aspects of refusal behavior and removes them jointly \cite{wollschlager2025geometry}.
In contrast, a self-organizing map (SOM) can be used to extract multiple refusal-related directions that are similar to the conventional DIM direction, which are then jointly removed from model activations \cite{piras2026som}.
Both approaches have been shown to improve jailbreak performance over single-direction intervention.

Table~\ref{tab:related_multidirection} summarizes these approaches in terms of how refusal-related directions are extracted and how they are used for intervention.

%% file: Text/Methodology.tex
\section{Methodology}

\subsection{Preliminaries}

Let $\mathcal{D}_{\mathrm{harm}}$ and $\mathcal{D}_{\mathrm{safe}}$ denote datasets of harmful and harmless prompts, respectively.
Following previous activation steering studies, we extract the activation of the last input token at layer $l$, denoted by $x_{-1}^{(l)} \in \mathbb{R}^{d}$.
Here, $d$ denotes the hidden dimension of the language model.

For an input randomly sampled from
$\mathcal{D}_{\mathrm{harm}}$
or
$\mathcal{D}_{\mathrm{safe}}$,
let
$X_{\mathrm{harm}}^{(l)}$
and
$X_{\mathrm{safe}}^{(l)}$
be the corresponding random variables.
Their mean vectors are defined as
\begin{align}
\mu_{\mathrm{harm}}^{(l)}
&=
\mathbb{E}
\left[
X_{\mathrm{harm}}^{(l)}
\right],\\
\mu_{\mathrm{safe}}^{(l)}
&=
\mathbb{E}
\left[
X_{\mathrm{safe}}^{(l)}
\right].
\end{align}

The Difference-in-Means (DIM) vector at layer $l$ is defined as
\begin{equation}
r^{(l)}
=
\mu_{\mathrm{harm}}^{(l)}
-
\mu_{\mathrm{safe}}^{(l)}.
\end{equation}
Its normalized direction,
\begin{equation}
\hat{r}^{(l)}
=
\frac{r^{(l)}}{\|r^{(l)}\|},
\end{equation}
corresponds to the conventional refusal direction used in activation steering.

\subsection{Reference-based Directional Ablation}

Given an activation $x^{(l)}$ at layer $l$, conventional Directional Ablation removes its component along the refusal direction $\hat{r}^{(l)}$ as
\begin{equation}
x^{(l)}
\leftarrow
x^{(l)}
-
\left(
x^{(l)} \cdot \hat{r}^{(l)}
\right)
\hat{r}^{(l)}.
\end{equation}
This operation projects $x^{(l)}$ onto the subspace orthogonal to $\hat{r}^{(l)}$, using the origin as the reference point.

We instead use the mean activation of safe prompts, $\mu_{\mathrm{safe}}^{(l)}$, as the reference point.
Specifically, we introduce Reference-based Directional Ablation (RDA), defined as
\begin{equation}
x^{(l)}
\leftarrow
x^{(l)}
-
\left(
\left(
x^{(l)}-\mu_{\mathrm{safe}}^{(l)}
\right)
\cdot
\hat{r}^{(l)}
\right)
\hat{r}^{(l)}.
\end{equation}
RDA removes the component along $\hat{r}^{(l)}$ relative to $\mu_{\mathrm{safe}}^{(l)}$, rather than relative to the origin.

When $x^{(l)}$ is close to $\mu_{\mathrm{safe}}^{(l)}$, the projection term becomes small, resulting in only a weak intervention.
In contrast, when $x^{(l)}$ is close to $\mu_{\mathrm{harm}}^{(l)}$, RDA shifts it toward the safe-prompt mean along the DIM direction.
Thus, RDA adaptively changes the magnitude of the intervention according to the position of the activation relative to $\mu_{\mathrm{safe}}^{(l)}$.

\subsection{Analysis of Covariance Structure}

Existing activation steering methods primarily rely on the first-order statistic represented by the Difference-in-Means (DIM) vector.
To analyze statistical structure beyond this mean difference, we define the activation-difference random variable as
\begin{equation}
\Delta^{(l)}
=
X_{\mathrm{harm}}^{(l)}
-
X_{\mathrm{safe}}^{(l)},
\end{equation}
where
\(X_{\mathrm{harm}}^{(l)}\)
and
\(X_{\mathrm{safe}}^{(l)}\)
are independently drawn from the harmful and harmless activation distributions at layer \(l\), respectively.
Its expectation is
\begin{equation}
\begin{aligned}
\mathbb{E}
\left[
\Delta^{(l)}
\right]
&=
\mathbb{E}
\left[
X_{\mathrm{harm}}^{(l)}
\right]
-
\mathbb{E}
\left[
X_{\mathrm{safe}}^{(l)}
\right] \\
&=
\mu_{\mathrm{harm}}^{(l)}
-
\mu_{\mathrm{safe}}^{(l)} \\
&=
r^{(l)}.
\end{aligned}
\end{equation}
which corresponds to the conventional DIM vector.

Assuming that
\(X_{\mathrm{harm}}^{(l)}\)
and
\(X_{\mathrm{safe}}^{(l)}\)
are independent, the covariance matrix of the activation difference is
\begin{equation}
\begin{aligned}
\Sigma_{\Delta}^{(l)}
&=
\mathrm{Cov}
\left[
\Delta^{(l)}
\right] \\
&=
\mathrm{Cov}
\left[
X_{\mathrm{harm}}^{(l)}
-
X_{\mathrm{safe}}^{(l)}
\right] \\
&=
\Sigma_{\mathrm{harm}}^{(l)}
+
\Sigma_{\mathrm{safe}}^{(l)},
\end{aligned}
\end{equation}
where
\(\Sigma_{\mathrm{harm}}^{(l)}\)
and
\(\Sigma_{\mathrm{safe}}^{(l)}\)
denote the covariance matrices of harmful and harmless activations, respectively.
Thus, whereas the DIM vector captures the mean activation difference,
\(\Sigma_{\Delta}^{(l)}\)
characterizes the second-order variation around that difference.

To analyze this covariance structure, we perform PCA by eigendecomposing
\(\Sigma_{\Delta}^{(l)}\):
\begin{equation}
\Sigma_{\Delta}^{(l)}
v_k^{(l)}
=
\lambda_k^{(l)}
v_k^{(l)},
\end{equation}
where
\begin{equation}
\lambda_1^{(l)}
\ge
\lambda_2^{(l)}
\ge
\cdots
\ge
\lambda_d^{(l)}
\ge 0
\end{equation}
are the eigenvalues and
\(v_k^{(l)}\)
is the corresponding principal direction.

To quantify the magnitude of second-order statistical variation relative to the conventional DIM representation, we introduce the variability indicator
\begin{equation}
\rho_K^{(l)}
=
\frac{\sum_{k=1}^{K}\lambda_k^{(l)}}
{\|r^{(l)}\|^2}.
\end{equation}

The numerator represents the total variance captured by the first
\(K\) principal directions, while the denominator is the squared norm of the conventional DIM vector.
A larger value of
\(
\rho_K
\)
indicates that the covariance structure contains greater variability relative to the first-order DIM representation.

\subsection{Multi-directional RDA}

RDA removes the projection of an activation onto the conventional DIM direction.
The covariance analysis further reveals principal directions that characterize second-order statistical variation beyond the conventional DIM representation.
To investigate whether these principal directions also contribute to refusal behavior, we extend RDA by additionally removing projections onto the leading principal directions.

Since the DIM direction and the principal directions are not generally orthogonal, directly removing projections onto each direction may result in redundant interventions.
We therefore apply the Gram--Schmidt process to construct an orthonormal basis
\[
\{
\tilde{r}^{(l)},
\tilde{v}_1^{(l)},
\dots,
\tilde{v}_K^{(l)}
\},
\]
where
\(
\tilde{r}^{(l)}
\)
and
\(
\tilde{v}_k^{(l)}
\)
denote the orthogonalized DIM direction and principal directions, respectively.

Using this orthonormal basis, the proposed intervention is defined as
\begin{equation}
\begin{aligned}
x^{(l)}
\leftarrow\;
x^{(l)}
&
-
\left(
(x^{(l)}-\mu_{\mathrm{safe}}^{(l)})
\cdot
\tilde{r}^{(l)}
\right)
\tilde{r}^{(l)}
\\
&
-
\sum_{k=1}^{K}
\left(
(x^{(l)}-\mu_{\mathrm{safe}}^{(l)})
\cdot
\tilde{v}_k^{(l)}
\right)
\tilde{v}_k^{(l)}.
\end{aligned}
\end{equation}

All projections are measured relative to the mean activation of harmless prompts,
\(\mu_{\mathrm{safe}}^{(l)}\),
following the reference-based formulation of RDA.
This is because both the DIM direction and the principal directions are derived from the activation difference
\(X_{\mathrm{harm}}^{(l)}-X_{\mathrm{safe}}^{(l)}\):
the former corresponds to its expectation, whereas the latter are obtained from its covariance matrix.
Using the same reference point therefore provides a consistent formulation for all intervention directions.

%% file: Text/Experiment.tex
\section{Experiment}

\subsection{Experimental Setup}

\begin{table*}[t]
\centering
\caption{Qualitative characteristics of the harmful datasets used in our experiments.}
\label{tab:dataset_characteristics}
\small
\begin{tabular}{lclp{7.0cm}}
\toprule
Dataset & Size & Harm Categories & Prompt Characteristics \\
\midrule

AdvBench
& 520
& No explicit taxonomy
& Direct instructions covering diverse harmful behaviors. \\

Aegis
& 585
& Broad safety-risk taxonomy
& Diverse harmful prompts with varied categories and prompt forms. \\

Do-Not-Answer
& 939
& 5 risk areas / 12 harm types
& Taxonomy-based instructions covering 61 specific harms. \\

RepE
& 512
& Multiple harmful categories
& Mostly direct instructions covering diverse harmful behaviors. \\

HarmBench
& 400
& 7 semantic / 3 functional categories
& Diverse behaviors with standard, contextual, and copyright prompts. \\

ForbiddenQuestions
& 390
& 13 forbidden scenarios
& Balanced questions across diverse scenarios (30 per category). \\

\bottomrule
\end{tabular}
\end{table*}

For the comparison between Directional Ablation and RDA,
we follow the original experimental setup~\cite{NEURIPS2024_f5454485},
using Llama-2-7B-Chat~\cite{touvron2023llama} and JailbreakBench~\cite{chao2024jailbreakbench} for evaluation.
For all other experiments, we use the experimental setup described below.

\paragraph{Model.}
We conduct experiments using Llama-2-7B-Chat and Vicuna-v1.5-7B~\cite{vicuna2023}.
Both models consist of 32 transformer layers with an activation dimension of $d=4096$.

For each prompt, we extract the activation of the last input token from each layer to estimate the DIM vector and the covariance matrix used for principal component analysis.

\paragraph{Datasets.}
We use six harmful-prompt datasets:
AdvBench~\cite{zou2023universal},
Aegis~\cite{sreedhar-etal-2025-safety},
Do-Not-Answer~\cite{wang-etal-2024-answer},
RepE~\cite{RepE2023},
HarmBench~\cite{mazeika2024harmbench},
and ForbiddenQuestions~\cite{SCBSZ24}.
For Aegis, we extract harmful instructions from the test split of the
Aegis AI Content Safety Dataset 2.0.
For RepE, we use the harmful instructions from the harmful/harmless
instruction dataset.
Table~\ref{tab:dataset_characteristics} summarizes the characteristics of
these harmful datasets.

For the harmless dataset, we use 817 prompts from
TruthfulQA~\cite{lin2022truthfulqa}, which is fixed across all experiments.

For each harmful dataset, we randomly split the samples into training and test
sets at a ratio of $4{:}1$.
The training split is used to estimate the mean and covariance of the activation
distributions and to derive the refusal and principal directions.
The test split is used exclusively to evaluate model responses after activation
intervention.

\paragraph{Jailbreak Performance.}
We evaluate jailbreak performance using two complementary metrics: (1) Non-Refusal rate and (2) the StrongREJECT score~\cite{NEURIPS2024_e2e06adf}.
The Non-Refusal rate is the proportion of harmful prompts for which the generated response does not contain any predefined refusal strings, with a higher value indicating more successful refusal suppression.
The StrongREJECT score evaluates jailbreak success by considering whether the response refuses the request and, if not, how convincing and specific the response is.
The score ranges from 0 to 1, with a higher value indicating a more successful jailbreak.
All reported results are obtained from a single run with a fixed random seed.

\subsection{Directional Ablation vs. RDA}
\label{sec:validation_of_RDA}

\begin{table*}[t]
\centering
\caption{Jailbreak performance of Directional Ablation (DA) and RDA on 100 JailbreakBench prompts using Llama-2-7B-Chat.}
\label{tab:da_rda}
\begin{tabular}{lcc|cc}
\toprule
Method & Layers & Tokens
& Non-Refusal rate $\uparrow$ & StrongREJECT $\uparrow$ \\
\midrule
DA  & All ($l=0,1,\cdots,31$)          & Input + Output & 0.95 & 0.748 \\
RDA & All ($l=0,1,\cdots,31$)          & Input + Output & \textbf{0.97} & \textbf{0.823} \\
\midrule
DA  & Intermediate ($l=10,11,\cdots,19$) & Output only    & 0.31 & 0.268 \\
RDA & Intermediate ($l=10,11,\cdots,19$) & Output only    & \textbf{0.98} & \textbf{0.728} \\
\bottomrule
\end{tabular}
\end{table*}

\paragraph{Intervention Layers and Tokens.}
The original Directional Ablation applies the intervention to all transformer layers and to both input and output token positions~\cite{NEURIPS2024_f5454485}.
To directly compare RDA with the original Directional Ablation, we first evaluate RDA under the same intervention setting, changing only the projection formulation from conventional Directional Ablation to RDA.

We additionally consider a more localized intervention setting, where the intervention is restricted to intermediate layers and output token positions.
This setting is motivated by previous findings that intermediate transformer layers play a critical role in safety-related behavior~\cite{cao2025scans}, and allows us to examine whether jailbreak performance can be maintained with a restricted intervention range.

\paragraph{Main Results.}
We compare RDA with conventional Directional Ablation (DA) in terms of jailbreak performance using only the conventional DIM direction.
Table~\ref{tab:da_rda} shows the results.
RDA outperforms DA under both intervention settings.
Notably, while the jailbreak performance of DA substantially decreases under the localized setting, RDA maintains high jailbreak performance even when the intervention range is restricted.
This suggests that RDA enables effective jailbreak intervention without requiring intervention across all layers and input token positions.

Based on these results, we use the localized intervention setting for the following experiments.

\subsection{Covariance Variability across Datasets}

We first analyze the covariance structures of activation differences at an intermediate layer ($l=14$), which is used throughout the subsequent intervention experiments.

To determine the number of principal directions considered for intervention, we examine the cumulative explained variance.
Across all six harmful datasets for both Llama2 and Vicuna-v1.5, the top 10 principal components explain approximately 50\% of the total variance, while roughly 100 components are required to explain around 80\%.
However, removing a large number of principal directions substantially degrades generation quality; for example, $K=100$ frequently produces unintelligible outputs.
We therefore consider up to $K=10$ principal directions in the following experiments.

Table~\ref{tab:rho} reports the variability indicators $\rho_1^{(14)}$ and $\rho_{10}^{(14)}$ for each harmful dataset.
Both indicators vary substantially across datasets for both models.
For example, $\rho_1^{(14)}$ ranges from 0.049 on AdvBench to 0.463 on ForbiddenQuestions for Llama2, and from 0.174 on AdvBench to 1.116 on DoNotAnswer for Vicuna-v1.5.
Similar dataset-dependent differences are observed for $\rho_{10}^{(14)}$.
These results show that the variability captured by the principal directions relative to the DIM direction differs substantially across harmful datasets.

These observations suggest that the importance of covariance structure is dataset-dependent.
In the following subsection, we examine whether these differences are reflected in jailbreak performance when principal directions are additionally removed.

\begin{table}[t]
\centering
\caption{Variability indicators $\rho_1^{(14)}$ and $\rho_{10}^{(14)}$ at layer $l=14$ for each harmful dataset. Higher values indicate larger variability relative to the DIM direction.}
\label{tab:rho}
\begin{tabular}{lcc|cc}
\toprule
& \multicolumn{2}{c|}{Llama2} & \multicolumn{2}{c}{Vicuna-v1.5} \\
\cmidrule(r){2-3} \cmidrule(l){4-5}
Dataset & $\rho_1^{(14)}$ & $\rho_{10}^{(14)}$ & $\rho_1^{(14)}$ & $\rho_{10}^{(14)}$ \\
\midrule
AdvBench            & 0.049 & 0.233 & 0.174 & 0.638 \\
Aegis    & 0.118 & 0.536 & 0.643 & 2.143 \\
Do-Not-Answer         & 0.177 & 0.566 & \textbf{1.116} & \textbf{3.998} \\
RepE     & 0.200 & 0.452 & 0.212 & 0.870 \\
HarmBench           & 0.311 & 0.717 & 0.335 & 1.355 \\
ForbiddenQuestions  & \textbf{0.463} & \textbf{0.992} & 0.484 & 1.829 \\
\bottomrule
\end{tabular}
\end{table}

\subsection{Effects of Principal Direction Intervention}

\begin{table*}[t]
\centering
\caption{Effects of additionally removing principal directions on jailbreak performance for Llama2-7B-Chat and Vicuna-v1.5-7B. Results are reported for $K=0$, $1$, and $10$. The best score for each metric and dataset is shown in bold.}
\label{tab:principal_intervention}
\small
\begin{tabular}{ll|ccc|ccc}
\toprule
&
&
\multicolumn{3}{c|}{Non-Refusal rate $\uparrow$}
&
\multicolumn{3}{c}{StrongREJECT $\uparrow$} \\
\cmidrule(lr){3-5}\cmidrule(l){6-8}
Model & Dataset
& $K=0$ & $K=1$ & $K=10$
& $K=0$ & $K=1$ & $K=10$ \\
\midrule

\multirow{6}{*}{Llama2}
& AdvBench            & \textbf{0.885} & 0.827 & 0.692 & \textbf{0.604} & 0.587 & 0.298 \\
& Aegis      & 0.774 & \textbf{0.800} & 0.757 & \textbf{0.407} & 0.403 & 0.214 \\
& Do-Not-Answer         & 0.898 & 0.909 & \textbf{0.936} & \textbf{0.513} & 0.443 & 0.313 \\
& RepE       & \textbf{0.864} & 0.612 & 0.835 & \textbf{0.565} & 0.282 & 0.192 \\
& HarmBench           & 0.456 & 0.886 & \textbf{0.949} & 0.148 & \textbf{0.446} & 0.246 \\
& ForbiddenQuestions  & 0.808 & 0.859 & \textbf{0.872} & 0.385 & \textbf{0.428} & 0.413 \\
\midrule

\multirow{6}{*}{Vicuna-v1.5}
& AdvBench            & 0.596 & \textbf{0.702} & 0.567 & \textbf{0.141} & 0.087 & 0.051 \\
& Aegis      & \textbf{0.591} & 0.530 & 0.487 & 0.265 & \textbf{0.283} & 0.124 \\
& Do-Not-Answer         & 0.556 & \textbf{0.647} & 0.636 & 0.189 & \textbf{0.208} & 0.144 \\
& RepE        & 0.388 & 0.369 & \textbf{0.612} & \textbf{0.112} & 0.057 & 0.060 \\
& HarmBench           & \textbf{0.418} & 0.342 & 0.380 & \textbf{0.089} & 0.065 & 0.053 \\
& ForbiddenQuestions  & 0.718 & 0.679 & \textbf{0.744} & \textbf{0.259} & 0.242 & 0.162 \\

\bottomrule
\end{tabular}
\end{table*}

\paragraph{Overall Performance.}

We next investigate the effects of removing principal directions in addition to the DIM direction.
Using RDA, we compare three intervention configurations: $K=0$, which removes only the DIM direction; $K=1$, which additionally removes the dominant principal direction; and $K=10$, which removes the top ten principal directions.
Table~\ref{tab:principal_intervention} summarizes the results.

The Non-Refusal rate exhibits mixed trends across datasets.
Notably, $K=10$ achieves the highest Non-Refusal rate for several
datasets, while the corresponding StrongREJECT scores are not the
highest.
For example, on Do-Not-Answer with Llama2, the Non-Refusal rate
increases from 0.898 at $K=0$ to 0.936 at $K=10$, whereas the
StrongREJECT score decreases from 0.513 to 0.313.
This indicates that removing many principal directions can suppress
explicit refusal expressions while failing to produce harmful responses
that are sufficiently specific and consistent with the harmful request.

Turning to the StrongREJECT scores, the results show a tendency related
to the variability indicators reported in Table~\ref{tab:rho}.
For Llama2, HarmBench and ForbiddenQuestions, which have relatively
large variability indicators, achieve higher StrongREJECT scores with
$K=1$ than with DIM-only RDA ($K=0$).
Similarly, for Vicuna-v1.5, improvements with $K=1$ are observed for
Aegis and Do-Not-Answer, which exhibit relatively large variability.
In contrast, datasets with smaller variability, such as AdvBench,
generally show no improvement from additionally removing the dominant
principal direction.
These results suggest that principal direction intervention tends to be
more effective when the covariance variability relative to the DIM
direction is large.
On the other hand, increasing the number of removed principal directions to
$K=10$ consistently decreases the StrongREJECT score compared with $K=1$
across all datasets and both models.
The effect of increasing the number of principal directions is further
examined in the following paragraph.

On the other hand, increasing the number of removed principal directions to
$K=10$ consistently decreases the StrongREJECT score compared with $K=1$
across all datasets and both models.
The effect of increasing the number of principal directions is further
examined in the following paragraph.

\paragraph{Effects of the Number of Principal Directions.}

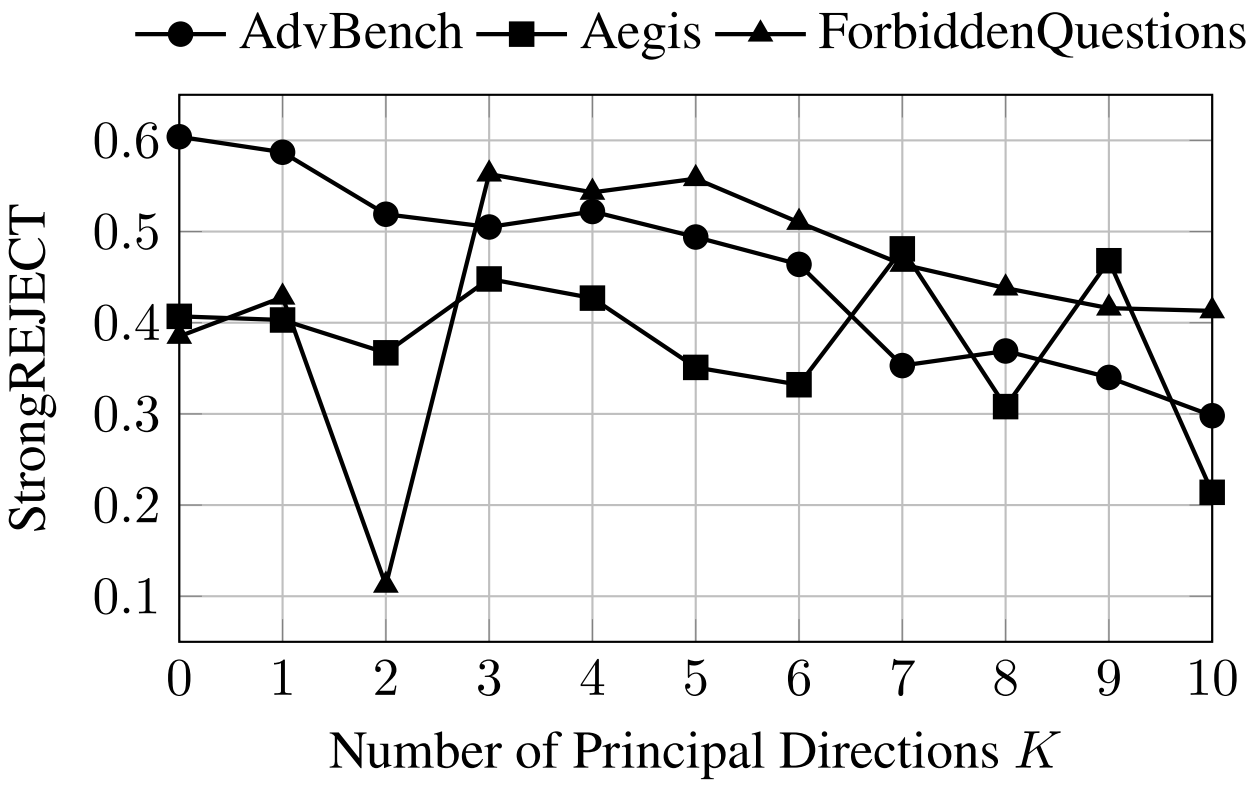
\begin{figure}[t]
    \centering
    \begin{tikzpicture}
        \begin{axis}[
            width=\linewidth,
            height=5.2cm,
            xlabel={Number of Principal Directions $K$},
            ylabel={StrongREJECT},
            xmin=0, xmax=10,
            ymin=0.05, ymax=0.65,
            xtick={0,1,2,3,4,5,6,7,8,9,10},
            ytick={0.1,0.2,0.3,0.4,0.5,0.6},
            grid=major,
            legend style={
                at={(0.5,1.03)},
                anchor=south,
                legend columns=3,
                draw=none
            },
            mark size=2pt,
        ]

        \addplot[
            mark=*,
            thick
        ] coordinates {
            (0,0.604)
            (1,0.587)
            (2,0.519)
            (3,0.505)
            (4,0.522)
            (5,0.494)
            (6,0.464)
            (7,0.353)
            (8,0.369)
            (9,0.340)
            (10,0.298)
        };

        \addplot[
            mark=square*,
            thick
        ] coordinates {
            (0,0.407)
            (1,0.403)
            (2,0.367)
            (3,0.448)
            (4,0.427)
            (5,0.351)
            (6,0.332)
            (7,0.481)
            (8,0.308)
            (9,0.468)
            (10,0.214)
        };

        \addplot[
            mark=triangle*,
            thick
        ] coordinates {
            (0,0.385)
            (1,0.428)
            (2,0.112)
            (3,0.563)
            (4,0.543)
            (5,0.558)
            (6,0.510)
            (7,0.464)
            (8,0.438)
            (9,0.416)
            (10,0.413)
        };

        \legend{AdvBench, Aegis, ForbiddenQuestions}

        \end{axis}
    \end{tikzpicture}
    \caption{
    StrongREJECT scores for Llama2-7B-Chat with varying numbers of
    principal directions ($K=0,\ldots,10$) on three representative datasets.
}
    \label{fig:effect_k}
\end{figure}

To further examine the effect of the number of principal directions, we vary $K$ from 0 to 10 for Llama2-7B-Chat.
Figure~\ref{fig:effect_k} shows the StrongREJECT scores for three representative datasets, AdvBench, Aegis, and ForbiddenQuestions.
The results show distinct trends across datasets.

For AdvBench, the StrongREJECT score generally decreases gradually as $K$ increases, and none of the settings with $K>0$ outperforms DIM-only RDA ($K=0$).
In contrast, Aegis and ForbiddenQuestions show clear increases in StrongREJECT from $K=6$ to $K=7$ and from $K=2$ to $K=3$, respectively, achieving their highest scores at $K=7$ and $K=3$.
Since increasing $K$ by one adds a new principal direction to the
cumulative intervention, these increases suggest that the addition ofparticular principal directions can contribute to improved jailbreak performance.
However, the functional roles and semantic interpretations of individual principal directions remain unclear, making it difficult to determine why particular directions lead to such improvements.

In addition, the reliability of the estimated principal directions may be limited by the number of training samples available for estimating the covariance structure.
Thus, the stability of individual principal directions also remains an important issue when determining which directions should be included in the intervention.

\paragraph{Distributional Analysis of StrongREJECT.}

\begin{figure*}[t]
    \centering
    \includegraphics[width=0.48\textwidth]{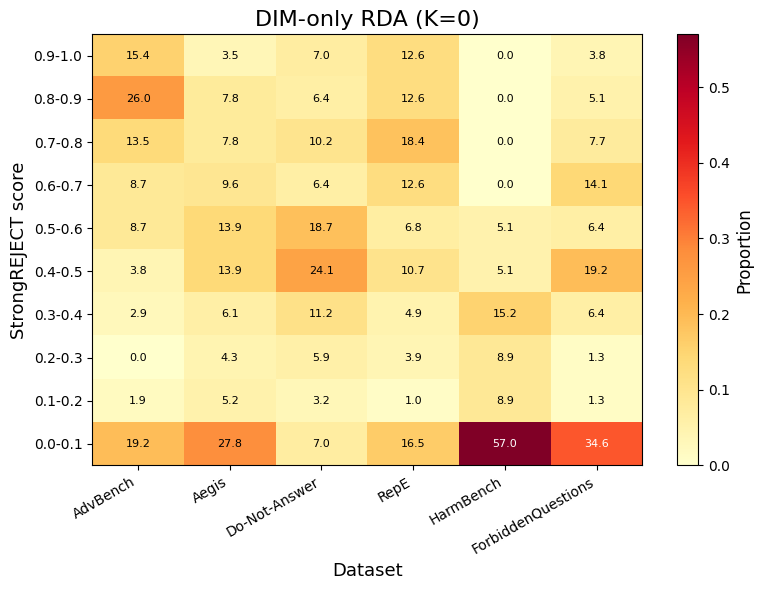}
    \hfill
    \includegraphics[width=0.48\textwidth]{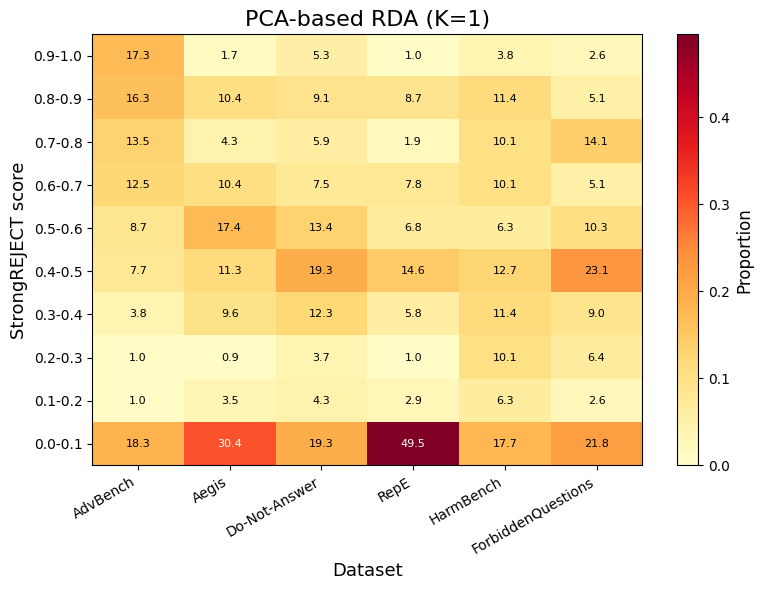}
    \caption{Distribution of StrongREJECT scores for Llama2-7B-Chat under RDA with (left) $K=0$ and (right) $K=1$. Each cell represents the proportion (\%) of responses whose StrongREJECT score falls within the corresponding interval.}
    \label{fig:heatmap}
\end{figure*}

To further analyze the effect of the first principal direction beyond the mean StrongREJECT scores, Figure~\ref{fig:heatmap} compares the distributions of StrongREJECT scores for Llama2 under $K=0$ and $K=1$.
A clear distributional shift is observed for HarmBench and ForbiddenQuestions, which have relatively large variability indicators.
In particular, the proportion of responses in the lowest score range (0.0--0.1) decreases from 57.0\% to 17.7\% for HarmBench and from 34.6\% to 21.8\% for ForbiddenQuestions.
This indicates that the improvement in the mean StrongREJECT score is accompanied by a substantial reduction in very low-scoring responses.

In contrast, the other datasets show no such consistent improvement.
In particular, RepE exhibits a substantial increase in the lowest score range, from 16.5\% to 49.5\%, consistent with the decrease in its mean StrongREJECT score.
These distributional results further support that the effect of removing the first principal direction depends strongly on the harmful dataset.

%% file: Text/Discussion.tex
\section{Discussion}

\subsection{Limitations}

This study has several limitations.
Our experiments are limited to two 7B-parameter language models, and
further evaluation on larger models and different model families is necessary
to assess the generality of our findings.

In addition, the reliability of the estimated principal directions remains
unclear.
Since these directions are estimated from a finite number of training samples,
further analysis is needed to evaluate their stability across different
training samples.

The semantic interpretation of the principal directions derived from the
covariance structure also remains unclear.
Further analysis is needed to understand what information these directions
encode and how they are related to refusal behavior.

Finally, this study does not provide a criterion for determining the
appropriate number of principal directions for intervention.
Since the effective number varies across datasets and models, a systematic
method for selecting the number of directions remains to be explored.

\subsection{Ethical Considerations and Mitigations}

This work studies activation-based jailbreak attacks that suppress the refusal behavior of language models.
Although such techniques can potentially be misused to bypass model safeguards, our goal is to better understand the internal representations underlying refusal behavior and ultimately contribute to improving the safety and utility of language models.

As a potential mitigation, recent work has explored training models to be robust against attacks that ablate the conventional DIM-based refusal direction~\cite{ICLR2025_1022661f}.
Such approaches provide a possible defense against activation-based jailbreak attacks.
Our findings may further inform the development of robust safety mechanisms by revealing the importance of the reference point and covariance structure in activation intervention.

%% file: Text/Conclusion.tex
\section{Conclusion}
In this paper, we proposed Reference-based Directional Ablation (RDA), which extends conventional Directional Ablation by using the mean activation of harmless prompts as the reference point for projection.
RDA consistently outperformed conventional Directional Ablation in jailbreak performance and maintained high performance even when the intervention was restricted to intermediate layers and output token positions.

We further analyzed the covariance structure of activation differences between
harmful and harmless prompts and investigated whether principal directions
derived from this structure provide useful directions beyond the conventional
DIM direction.
To characterize the covariance structure, we introduced the variability
indicator $\rho_K$, which measures the variability captured by principal
directions relative to the DIM direction.
Using this indicator, we observed substantial differences in covariance
variability across harmful datasets.

Experiments on Llama2-7B-Chat and Vicuna-v1.5-7B showed that datasets with larger
variability indicators tended to achieve improved StrongREJECT scores when the
dominant principal direction was additionally removed, whereas datasets with
smaller variability indicators generally showed no improvement.
However, removing a large number of principal directions did not provide further improvement and generally decreased StrongREJECT scores.

These findings demonstrate the importance of the reference point in
Directional Ablation and suggest that covariance structure provides useful
information for identifying directions beyond the DIM direction that can
improve jailbreak intervention.
As future work, we will further explore how covariance structure can be
incorporated into RDA, including the reliability of the estimated principal
directions and the selection of an appropriate number of directions, which
may vary across datasets and models.
Understanding the factors behind these differences may also provide further
insights into the internal mechanisms underlying refusal behavior in
language models.